%% file: main.tex
\documentclass[11pt]{article}
\usepackage[preprint]{acl}

\usepackage{times}
\usepackage{latexsym}
\usepackage[T1]{fontenc}
\usepackage[utf8]{inputenc}
\usepackage{microtype}
\usepackage{inconsolata}
\usepackage{amsmath,amssymb}
\usepackage{booktabs}
\usepackage{multirow}
\usepackage{graphicx}
\usepackage{xspace}
\usepackage{pifont}
\newcounter{mvmalgorithm}

\newcommand{\VM}{Visual Margin\xspace}
\newcommand{\MVM}{Momentum Visual Margin\xspace}

\title{Momentum Visual Margin for Mitigating Hallucinations\\
       in Diffusion Multimodal Large Language Models}

\newcommand{\emailpart}[2]{\mbox{\href{mailto:#1}{\textcolor{black}{\texttt{#2}}}}}
\newcommand{\mailaddr}[1]{\emailpart{#1}{#1}}
\author{%
  Yanyu Qian\textsuperscript{1}\quad
  Yue Tan\textsuperscript{2}\quad
  Yiming Xu\textsuperscript{3}\quad
  Xin Zheng\textsuperscript{4}\quad
  Enguang Zuo\textsuperscript{5}\quad
  Yixin Liu\textsuperscript{2}\\[1pt]
  \small
  \textsuperscript{1}\,Nanyang Technological University, Singapore\qquad
  \textsuperscript{2}\,Griffith University, Australia\\[-1pt]
  \small
  \textsuperscript{3}\,Xi'an Jiaotong University, China\quad
  \textsuperscript{4}\,RMIT University, Australia\quad
  \textsuperscript{5}\,Xinjiang University, China\\
  \footnotesize
  \mailaddr{yanyu003@e.ntu.edu.sg}\quad
  \texttt{\{\emailpart{yue.tan@griffith.edu.au}{yue.tan},%
            \emailpart{yixin.liu@griffith.edu.au}{yixin.liu}\}@griffith.edu.au}\\[-1pt]
  \footnotesize
  \mailaddr{xuyiming@xjtu.edu.cn}\quad
  \mailaddr{xin.zheng2@rmit.edu.au}\quad
  \mailaddr{zeg@xju.edu.cn}%
}

\hypersetup{
  pdftitle={Momentum Visual Margin for Mitigating Hallucinations in Diffusion Multimodal Large Language Models},
  pdfauthor={Yanyu Qian, Yue Tan, Yiming Xu, Xin Zheng, Enguang Zuo, Yixin Liu}
}

\begin{document}

\renewcommand{\arraystretch}{0.80}
\maketitle
\renewcommand{\arraystretch}{1}

\begin{abstract}
\input{00-abstract/abstract}
\end{abstract}

\input{01-intro/intro}

\input{02-relatedwork/relatedwork}

\input{03-preliminaries/preliminaries}

\input{04-method/method}

\input{05-experiment/experiment}

\input{06-conclusion/conclusion}

\section*{Limitations}

Although \emph{\MVM} demonstrates consistent improvements on POPE and MME, our evaluation mainly focuses on object existence and selected visual judgments, including counting, spatial position, and color recognition. These benchmarks provide clear correctness criteria and are suitable for controlled hallucination evaluation. Nevertheless, more open-ended settings, such as detailed image description, multi-turn visual dialogue, and complex multimodal reasoning, may involve more diverse unsupported claims and longer contextual dependencies. Evaluating our method in these scenarios would further clarify its generality. In addition, our experiments are conducted on two representative dMLLM backbones with a fixed response length and number of denoising steps. While the results demonstrate consistent effectiveness across both models, future work could examine broader model families, decoding configurations, and multilingual settings. Finally, our method compares predictions under the original and reference images at each denoising step, introducing additional inference computation despite requiring no training. Moreover, \emph{\VM} measures relative visual support rather than directly verifying factual correctness, and therefore does not guarantee hallucination-free responses. Future work could explore more efficient estimation of visual support and its integration with explicit visual verification.
\bibliography{custom}

\clearpage
\appendix
\input{appendix/appendix}

\end{document}

%% file: 00-abstract/abstract.tex
Diffusion multimodal large language models (dMLLMs) offer a promising paradigm for multimodal text generation but remain vulnerable to hallucinations. During denoising, confidence-based position selection may commit visually unsupported predictions, introducing misleading context for subsequent steps. To address this issue, we propose \emph{\MVM}, a training-free decoding method that guides position selection using relative visual support. Specifically, we define \emph{\VM} to assess how the image strengthens or weakens the model’s current preference. Then, we introduce candidate-consistent momentum to stabilize this signal and progress-aware weighting to gradually shift emphasis from visual support to prediction confidence as decoding progresses. Together, these components reweight prediction confidence to prioritize visually supported predictions while allowing weakly supported choices to be reconsidered before commitment. Experiments across multiple backbones and benchmarks demonstrate consistent improvements over existing baselines, with ablation and sensitivity analyses supporting the effectiveness and robustness of \MVM.

%% file: 01-intro/intro.tex
\section{Introduction}
\label{sec:introduction}

Diffusion multimodal large language models (dMLLMs) have recently emerged as an alternative to autoregressive models for multimodal text generation~\cite{li2026lavida,you2026llada}. Conditioned on images and textual queries, dMLLMs generate responses through iterative denoising, predicting multiple masked positions in parallel and revealing a selected subset at each step. This process supports flexible generation orders, while bidirectional attention enables each prediction to use available context on both sides of its position~\cite{nie2026large,sahoo2406simple}. Despite these advantages, dMLLMs, like conventional autoregressive multimodal large language models (MLLMs), can still produce hallucinations: they may misinterpret the image and consequently generate content that is inconsistent with the visual information in the input~\cite{songdiffusion,li2023evaluating,guan2024hallusionbench}.

\begin{figure}[t]
    \centering
    \includegraphics[width=\columnwidth]
    {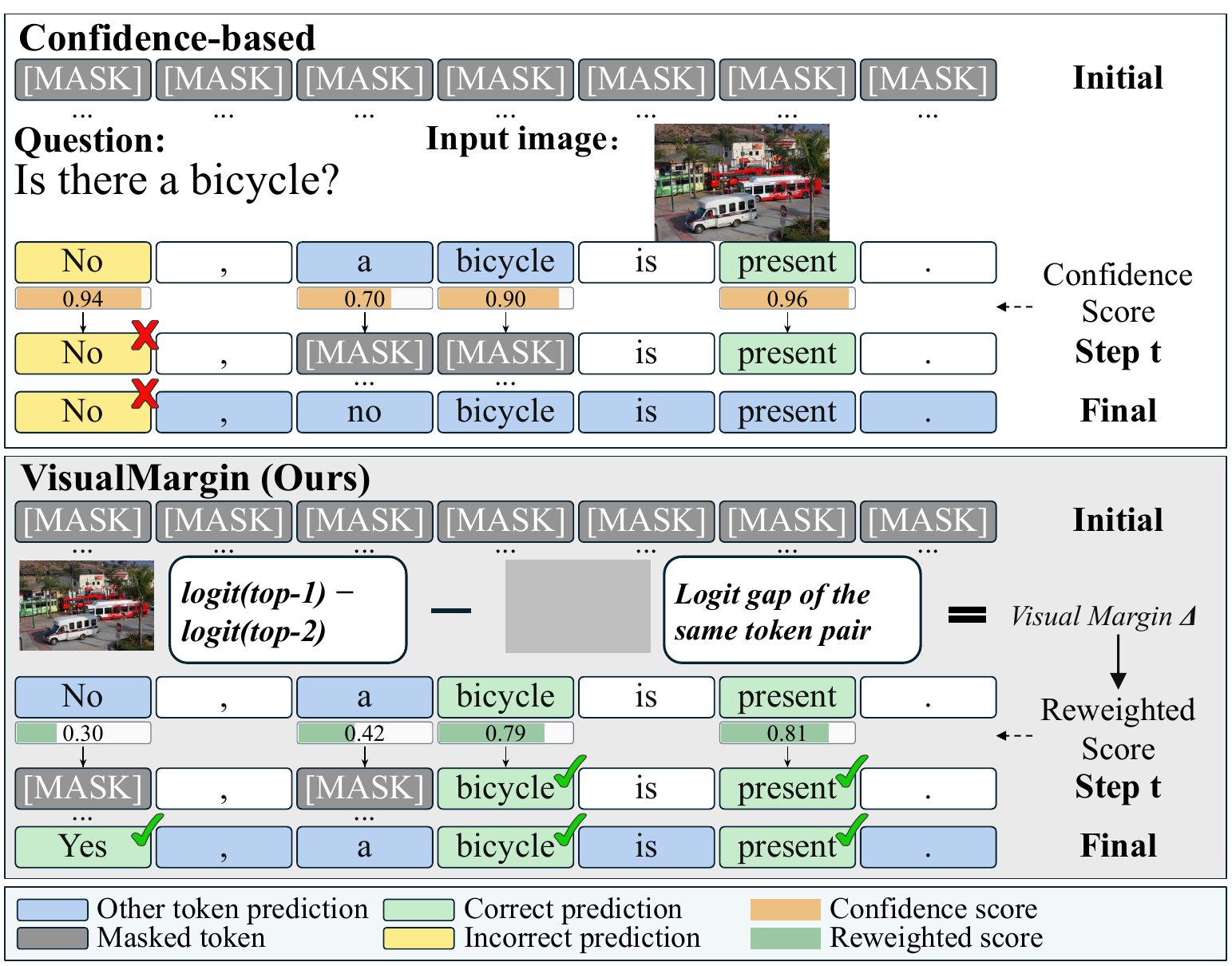}
    \caption{VisualMargin assesses relative visual support
    by comparing the logit gaps of the same candidate pair
    under the original and reference images, guiding which
    predictions are revealed first.}
    \label{fig:visualmargin_intro}
\end{figure}

This reliability concern motivates research on \textbf{decoding-based hallucination mitigation}, which aims to suppress hallucinated content by intervening in token selection during generation~\cite{favero2024multi,chen2024halc}.
Decoding-based hallucination mitigation has attracted growing attention in the context of MLLMs, with existing solutions based on contrastive decoding or attention-based interventions~\cite{leng2024mitigating,liu2024paying,huang2024opera}. Despite their effectiveness, most of these approaches are tailored for autoregressive MLLMs and may not be well suited to dMLLMs due to their different decoding mechanisms~\cite{qin2026unmasking}.
For autoregressive MLLMs, decoding-based hallucination mitigation focuses on selecting a visually supported token from the vocabulary for a single next position. In dMLLMs, however, each step produces predictions at multiple masked positions, turning decoding into a joint selection of tokens to unmask~\cite{yang2026mmada,israel2026accelerating}. In this case, hallucination mitigation requires jointly assessing and selecting the most reliable predictions at multiple positions to reveal, considering both prediction confidence and text-visual consistency.
This raises a natural question: ``\textbf{\textit{how can we identify reliable token predictions to reveal at each diffusion step?}}''

As hallucination in multimodal models often manifests as inconsistency between generated content and visual evidence, whether a prediction is supported by the input image provides an important signal for assessing its reliability~\cite{gunjal2024detecting,jing2024faithscore}.
Following this intuition, for dMLLMs, we assess how strongly the image supports each position's current prediction by comparing its relative preference with and without visual information~\cite{xiao2024seeing,leng2024mitigating}.
Specifically, we introduce \textbf{\textit{\VM}} as a reliability indicator that measures how much the image strengthens the current prediction relative to its runner-up token.
Holding the textual context fixed, {\VM} measures the change in the logit gap for this same candidate pair between the original image and a distorted reference image. A larger Visual Margin indicates stronger visual support and thus greater consistency with the input image.
This yields a simple hallucination mitigation strategy for dMLLMs: as illustrated in Figure~\ref{fig:visualmargin_intro}, we combine \VM with prediction confidence to rerank masked positions and select which current predictions to commit at each diffusion step.

Although \VM provides a useful measure of visual support, the \VM values at different steps can be sensitive to context changes during denoising, leading to unstable decoding decisions. Empirical observations in Figure~\ref{fig:momentum_example} show that revealing tokens in some steps can cause sharp increases or decreases in the visual margins of remaining predictions. These fluctuations can cause incorrect predictions to be committed too early or visually supported predictions too late. \textit{Moreover}, as this context accumulates, the balance between visual support and prediction {confidence} also changes. Early in decoding, the sparse response context provides few clues for unresolved predictions, making visual evidence particularly important for object and attribute judgments. As more object and attribute predictions are committed, the growing context reduces the model's reliance on visual evidence~\cite{pmlr-v267-li25ca,tang2025seeing}. Accordingly, visual support should receive greater emphasis early in decoding, while prediction confidence becomes more important as decoding progresses. The above limitations lead to our second question: ``\textbf{\textit{how can we adapt \VM to handle fluctuating visual support and decoding progress during generation?}}''

Motivated by these questions, we propose \textbf{\textit{\MVM}}, a training-free decoding method that reweights prediction confidence to mitigate hallucinations in dMLLMs. We first compute \VM{} for each masked position, serving as the basis for reliability-aware prediction selection. Then, we accumulate \VM across steps using momentum, as long as the top-1 and runner-up tokens remain unchanged. The momentum reduces the influence of transient fluctuations on position selection~\cite{zou2026breaking}. Beyond stabilizing visual support, we also adapt its weight as decoding progresses, emphasizing visual evidence early and gradually shifting toward prediction {confidence} as more tokens are revealed, thereby reducing the chance of committing unreliable predictions for hallucination mitigation. To evaluate our design, we conduct experiments on two representative dMLLMs across two standard hallucination and general benchmarks. The results show that \MVM{} outperforms existing baselines, while ablation, robustness, and sensitivity analyses further validate its key components and the stability of these gains.

%% file: 02-relatedwork/relatedwork.tex
\section{Related Work}

\subsection{Diffusion Multimodal Large Language Models}

\begin{figure*}[t]
    \centering
    \includegraphics[width=\textwidth]
    {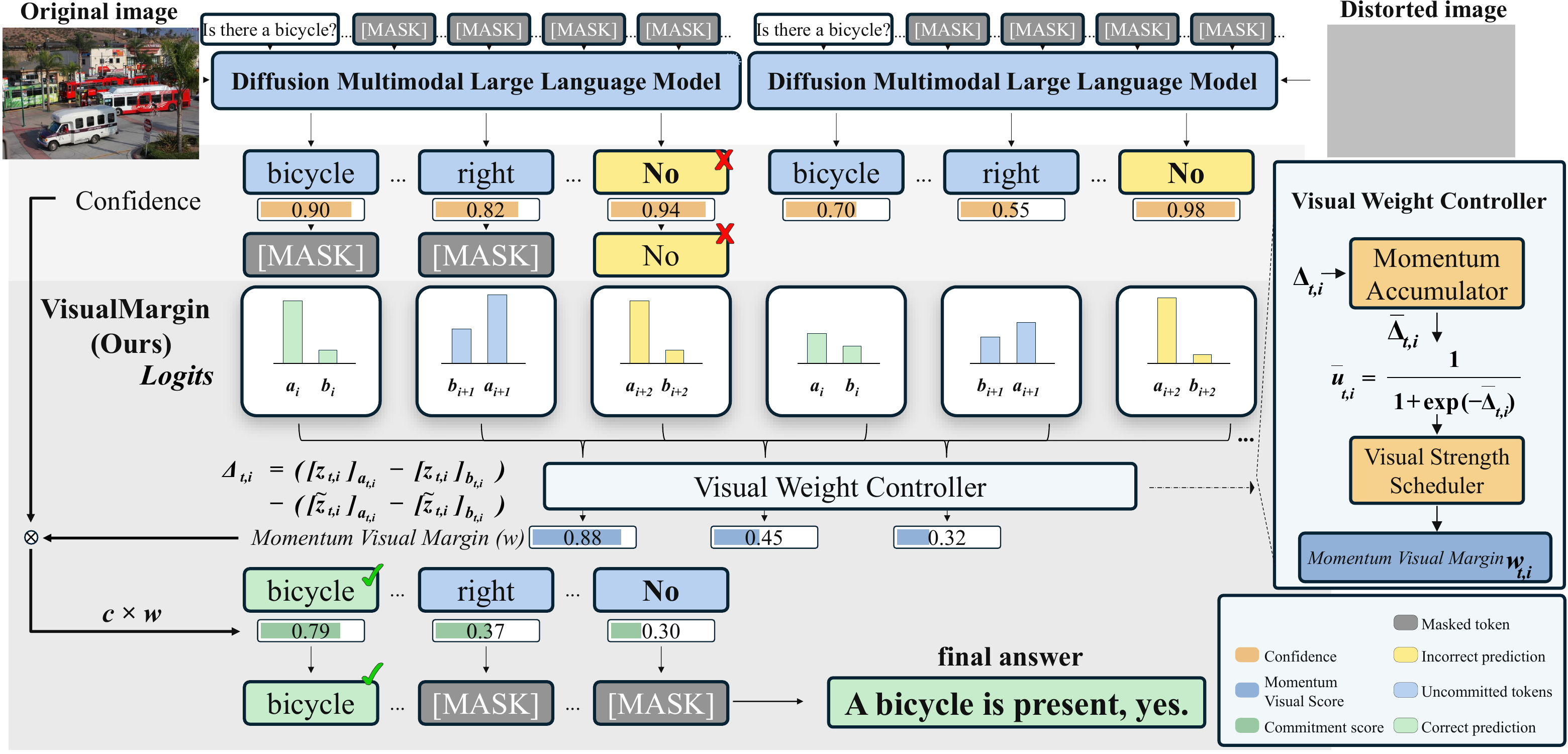}
    \caption{Overview of Momentum Visual Margin, comprising candidate-level visual margins, candidate-consistent momentum, and progress-aware weighting for prediction selection.}
    \label{fig:visualmargin_overview}
\end{figure*}

Multimodal large language models (MLLMs) typically connect a visual encoder to a language model and are trained to follow instructions involving images and text~\cite{liu2023visual,dai2023instructblip}. This design supports visual question answering and open-ended description, but
access to an image does not ensure that every generated claim is grounded in it. Models may still produce objects or attributes that fit the surrounding text but are absent from the image~\cite{zhou2024analyzing,zheng2025lvlms}.

Diffusion language models (dLLMs) generate text by iteratively predicting masked tokens rather than following a fixed left-to-right order~\cite{he2023diffusionbert,shi2024simplified}. dMLLMs such as LLaDA-V and LaViDa extend this process to image-conditioned generation, where the reveal order shapes the context available for subsequent predictions.

\subsection{Decoding-Based Hallucination Mitigation}

Decoding-based hallucination mitigation aims to improve the consistency between generated responses and image content by adjusting predictions during generation.
Contrastive decoding compares predictions under original and perturbed inputs to recalibrate token scores~\cite{wang2024mitigating,liu2025multi}.
Other methods adjust attention weights or hidden representations during decoding to strengthen the influence of visual information on token predictions~\cite{li2026cross,su2025activation}.

In autoregressive MLLMs, these interventions primarily operate on the next-token prediction within a fixed generation order.
In dMLLMs, each denoising step predicts multiple masked positions and selects a subset for commitment.
The selected predictions become context for later steps, so deciding which positions to reveal affects the subsequent generation.
Recent work has begun to address this setting by calibrating masked-position representations or using visual attention to guide token revealing~\cite{qin2026unmasking,narnaware2026visage}.
Our method uses the relative visual support for each position's current prediction to guide this selection.
We accumulate this support across steps while the candidate pair remains unchanged, then adjust its influence according to decoding progress.

%% file: 03-preliminaries/preliminaries.tex
\section{Preliminaries}

We consider a dMLLM parameterized by $\theta$, conditioned
on image embeddings $V\in\mathbb R^{N_v\times D}$ and
query embeddings $X\in\mathbb R^{N_x\times D}$,
where $N_v$ and $N_x$ are the corresponding token counts
and $D$ is the hidden dimension.
The response initially contains $N_m$ masked positions.
At denoising step $t$, the model predicts all remaining
masked positions $i\in\mathcal M_t$ in parallel, assigning
each token $w\in\mathcal T$ the probability
$p_t(w\mid i)=\operatorname{softmax}
(f_\theta(V,X,Y^{(t)})_i)_w$.
Here, $Y^{(t)}$ is the current response state, and
$f_\theta(V,X,Y^{(t)})_i$ gives the vocabulary logits.
The decoder selects $\mathcal R_t\subseteq\mathcal M_t$
with $|\mathcal R_t|=k_t$ and sets
$Y^{(t+1)}_i=\arg\max_{w\in\mathcal T}p_t(w\mid i)$
for each $i\in\mathcal R_t$.
All other positions remain unchanged, and unresolved
positions are predicted again at the next step.

We formulate decoding-based hallucination mitigation
as visually guided position selection.
For each masked position $i\in\mathcal M_t$, let
$s_{t,i}$ denote a selection score that combines
prediction confidence with visual support.
Under the original reveal budget $k_t$, we select
the commitment set as
$\mathcal R_t=\arg\max_{A\subseteq\mathcal M_t,\,|A|=k_t}
\sum_{i\in A}s_{t,i}$.
Since committed tokens provide context for subsequent
predictions through bidirectional attention, our
objective is to construct $s_{t,i}$ to prioritize
visually supported predictions, reducing incorrect
commitments and their influence on later denoising steps.

%% file: 04-method/method.tex
\section{Methodology}
\label{sec:method}

We present \emph{\MVM}, a training-free method that mitigates hallucinations through visually guided position selection (Figure~\ref{fig:visualmargin_overview}).
First, \emph{\VM} measures the change in the top-1/runner-up logit gap between original and reference images (Sec.~\ref{sec:visual_margin}).
We then smooth these margins with momentum while the candidate pair remains unchanged, reducing context-induced fluctuations (Sec.~\ref{sec:visual_momentum}).
Finally, the smoothed margins reweight confidence to select $k_t$ positions per step, emphasizing visual support early and confidence later (Sec.~\ref{sec:visual_strength}).

\begin{figure}[t]
    \centering
    
    \includegraphics[width=\columnwidth]
    {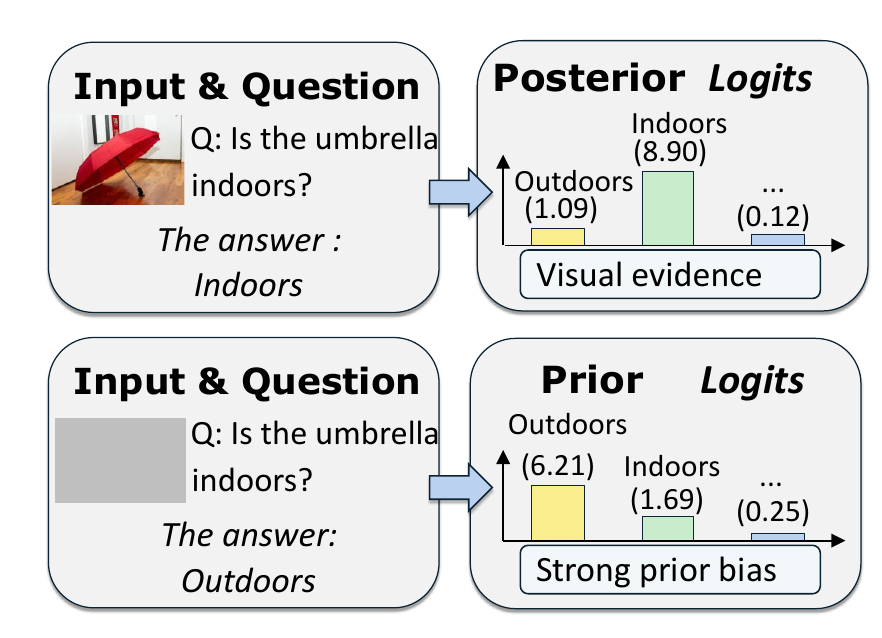}
    \caption{
    LLaDA-V predictions for an indoor/outdoor question about an image showing an umbrella indoors. The original and distorted images are evaluated with the question and response state held fixed.
    }
    \label{fig:umbrella_example}
\end{figure}

\subsection{Candidate-Level Visual Margin}
\label{sec:visual_margin}

Multimodal hallucinations occur when generated content is inconsistent with the input image, such as mentioning absent objects or assigning incorrect attributes to
visible objects.
One hypothesis is that these hallucinations arise when language priors and learned object associations outweigh visual evidence~\cite{zhou2024analyzing}.
To verify this hypothesis on dMLLMs, we examine how the image affects the model's judgment at each step and what the model would default to answer when scene content is removed. 

\noindent\textbf{Motivating Example.}
We present LLaDA-V with an image showing an umbrella indoors and ask whether the scene is indoors or outdoors.
As shown in Figure~\ref{fig:umbrella_example}, the model favors \texttt{Outdoors} under the distorted image, consistent with the learned association between umbrellas and outdoor settings.
The original image reverses this preference, leading to the correct answer, \texttt{Indoors}. 
This example shows that visual evidence can reverse the model's preference. However, it may also weaken a candidate's advantage without changing the ranking. Therefore, we measure how the image changes the gap between competing candidates to capture visual influence even when their ranking remains unchanged. This simple quantity, termed \VM{}, can serve as a visual-support signal for assessing the reliability of current predictions.

\noindent\textbf{Visual Margin.}
Based on the hypothesis that language priors can outweigh visual evidence, we introduce \emph{\VM} to assess the
visual support for the current prediction.
Specifically, we compare candidate score gaps under the
original and distorted images to determine whether scene
information strengthens or weakens this prediction's
relative advantage.

To suppress image-specific content, we construct $\widetilde I=\mathcal D(I)$ by replacing all pixels of the original image $I$ with a constant gray value while preserving its dimensions.
Then, we obtain $V$ and $\widetilde V$ using the same visual encoder.
Finally, at denoising step $t$, we compute logits for each masked position $i\in\mathcal M_t$ under both visual inputs, keeping $X$ and $Y^{(t)}$ fixed:
\begin{equation}
\mathbf z_{t,i}(V')
=
f_\theta(V',X,Y^{(t)})_i,
\quad V'\in\{V,\widetilde V\}.
\label{eq:paired_logits}
\end{equation}
We write $\mathbf z_{t,i}=\mathbf z_{t,i}(V)$ and $\widetilde{\mathbf z}_{t,i}=\mathbf z_{t,i}(\widetilde V)$ for the original-image and distorted-image logits, respectively.

At each masked position $i$, we select the top-1 token $a_{t,i}$ and the top-2 token $b_{t,i}$ from this distribution:
\begin{equation}
\begin{aligned}
a_{t,i}
&=\arg\max_{w\in\mathcal T}p_t(w\mid i),\\
b_{t,i}
&=\arg\max_{w\in\mathcal T\setminus\{a_{t,i}\}}
p_t(w\mid i).
\end{aligned}
\label{eq:top_two_candidates}
\end{equation}
To isolate the image's contribution to the top-1 token's advantage over its strongest competitor, we define \emph{\VM} as the change in their logit gap between the two visual inputs:
\begin{equation}
\begin{aligned}
\Delta_{t,i}
={}&\bigl(
[\mathbf z_{t,i}]_{a_{t,i}}
-
[\mathbf z_{t,i}]_{b_{t,i}}
\bigr)\\
&-\bigl(
[\widetilde{\mathbf z}_{t,i}]_{a_{t,i}}
-
[\widetilde{\mathbf z}_{t,i}]_{b_{t,i}}
\bigr).
\end{aligned}
\label{eq:visual_margin}
\end{equation}

\emph{\VM} measures how the original image changes the current top-1 token's advantage over its competitor, relative to the distorted reference. Specifically, \textbf{higher values} indicate stronger relative visual support for the current preference; whereas \textbf{lower values} indicate weaker support or, when negative, opposition to that preference. Thus, a token can remain the model's first choice even when the image weakens its advantage, highlighting the distinction between prediction confidence and visual support.

In the decoding process of dMLLM, we can use \emph{\VM} to reweight prediction confidence, giving predictions with stronger relative visual support higher priority at comparable confidence. Deferring weakly supported predictions during decoding can let the model reconsider the prediction as the denoising context evolves. If the current top-1 token is replaced by its competitor or another candidate, the new token's visual margin may indicate stronger visual support and, together with its confidence, support immediate commitment.

\begin{figure}[t]
    \centering
    \includegraphics[width=\linewidth]{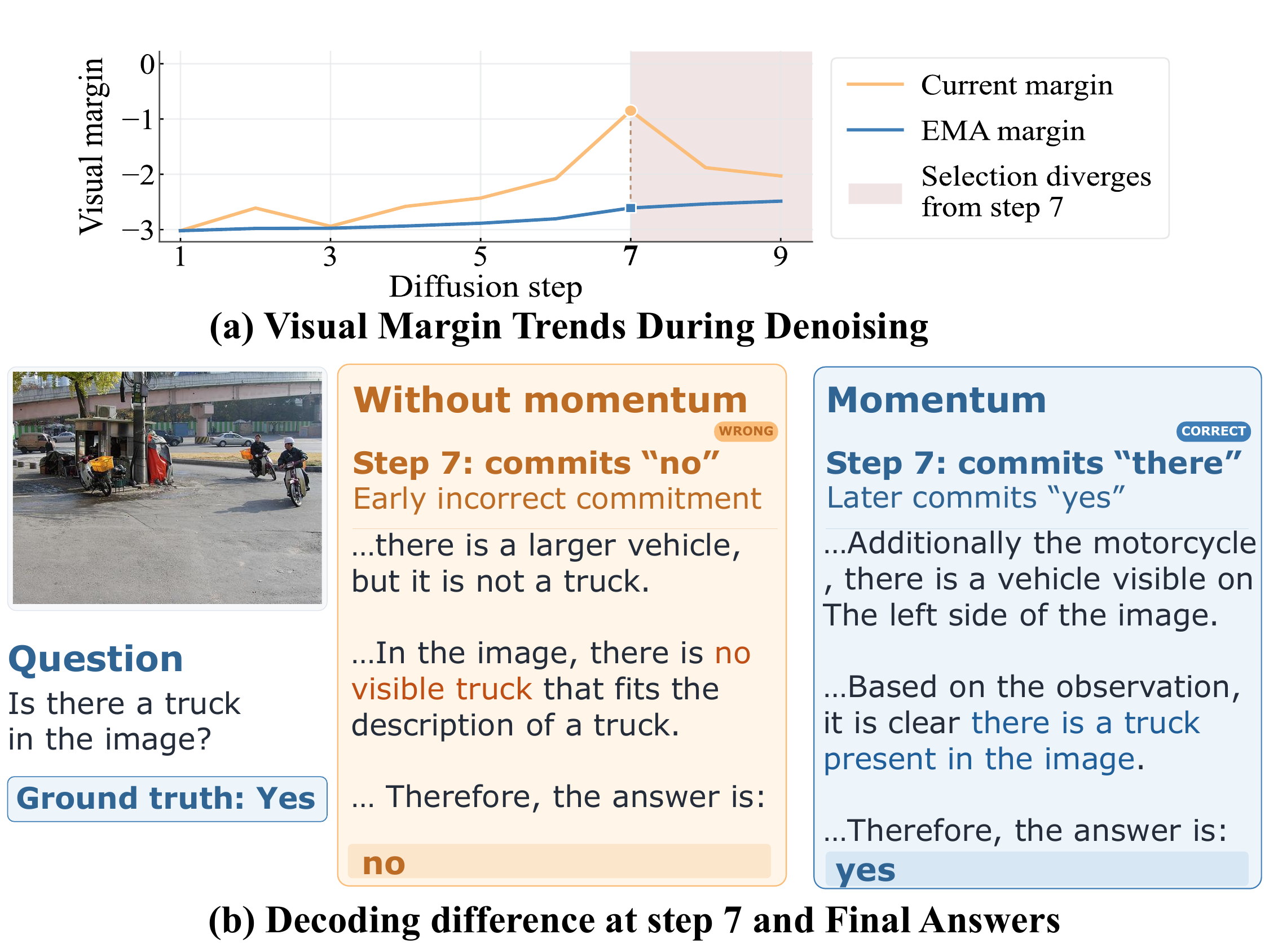}
    \caption{
    Effect of visual momentum on LLaDA-V for ``Is there a truck in the image?'' (a) Raw and smoothed visual margins. (b) Step-7 position selections and final responses from the same initial state.
    }
    \label{fig:momentum_example}
\end{figure}

\begin{figure}[t]
    \centering
    \includegraphics[width=\linewidth]{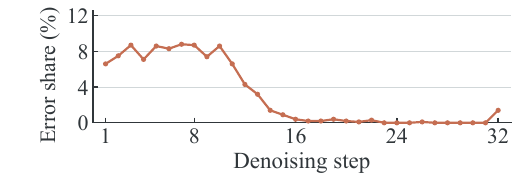}
    \caption{
    Distribution of hallucinated object tokens across denoising steps in LLaDA-V responses to open-ended questions on 500 images. 
    }
    \label{fig:error_distribution}
\end{figure}

\subsection{Candidate-Consistent Visual Momentum}
\label{sec:visual_momentum}

Although \VM provides a simple and useful reliability measure at a single diffusion step, directly applying it to the entire diffusion process reveals a potential limitation. During diffusion decoding, newly revealed tokens update the textual context in both branches, causing \emph{\VM} to fluctuate even though the image remains fixed. As a result, a single-step margin may be an unreliable indicator of sustained visual support, leading to premature or unnecessarily delayed commitment. To address this limitation, we introduce visual momentum by combining the current margin with earlier margins for the same candidate pair. The core idea is that the momentum mechanism can reduce the influence of transient fluctuations on position selection.

\input{tables/pope_main.tex}

\noindent\textbf{Motivating Example.}
To examine this idea, we compare decoding with and without visual momentum on an image containing a truck.
We ask LLaDA-V whether a truck is present, for which the correct answer is \texttt{Yes}, as shown in Figure~\ref{fig:momentum_example}(b).
Unfortunately, the visual margin for \texttt{No} rises sharply at step 7 after remaining low in earlier steps (Figure~\ref{fig:momentum_example}(a)).
Without momentum, this sudden rise increases the position's selection priority, and the model commits \texttt{No} at that step.
With momentum, the earlier low margins moderate this rise, so the model instead commits \texttt{there} at another position and later produces the correct answer, \texttt{Yes}.

\noindent\textbf{Candidate-Consistent Momentum.}
Motivated by this, we combine the current visual margin with earlier margins. Since \VM{} is defined for an ordered candidate pair, we accumulate margins only while the pair remains unchanged; otherwise, we reset the accumulated value to the current margin. 
Specifically, for each masked position, we maintain the ordered pair $c_{t,i}=(a_{t,i},b_{t,i})$ and update
\begin{equation}
\bar\Delta_{t,i}=
\begin{cases}
\beta\bar\Delta_{t-1,i}+(1-\beta)\Delta_{t,i},
& c_{t,i}=c_{t-1,i},\\
\Delta_{t,i},
& \text{otherwise},
\end{cases}
\label{eq:visual_momentum}
\end{equation}
where $\beta\in[0,1)$ controls momentum, initialized with $\bar\Delta_{t,i}=\Delta_{t,i}$. The visual weight is $\bar u_{t,i}=\sigma(\bar\Delta_{t,i})$, where $\sigma$ denotes sigmoid.

Returning to Figure~\ref{fig:momentum_example}(a), momentum dampens the sharp rise at step 7. More generally, it also moderates the response to sustained increases or decreases in the margin, which may arise as the textual context evolves. By incorporating earlier evidence, momentum allows the visual weight to adjust gradually to these changes, making position selection less sensitive to individual context updates.

\subsection{Progress-Aware Visual Strength}
\label{sec:visual_strength}

Although candidate-consistent momentum stabilizes visual support across steps, it does not account for how the balance between visual support and prediction confidence changes during decoding.
Early predictions have little response context to draw on, whereas later predictions can use the information provided by previously revealed tokens.
This motivates us to examine how errors are distributed across decoding steps and adapt the strength of visual weighting accordingly.

\noindent\textbf{Motivating Example.}
We evaluate LLaDA-V on 500 COCO 2014 validation images
with one open-ended question per image.
Using CHAIR-style object matching~\cite{rohrbach2018object},
we identify hallucinated object mentions and track the reveal
steps of their associated tokens.
Figure~\ref{fig:error_distribution} reports each step's share
of these tokens, showing an early concentration despite equal
reveal counts.
To limit potential error propagation, we emphasize visual
support early and gradually shift toward prediction confidence
as the response context accumulates.

\noindent\textbf{Progress-Aware Visual Weighting.}
We measure decoding progress by the remaining masked proportion, $r_t=|\mathcal M_t|/N_m$, where $N_m$ is the initial number of masked response positions, and define the progress-aware visual weight as
$w_{t,i}=(\bar u_{t,i})^{\lambda r_t}$.
The selection score is then
\begin{equation}
s_{t,i}
=
p_t(a_{t,i}\mid i)\,w_{t,i},
\label{eq:commitment_score}
\end{equation}
where $\lambda\geq0$ controls the initial weighting strength. Since $\bar u_{t,i}\in(0,1)$, a larger exponent penalizes low visual weights more strongly, favoring visually supported predictions at comparable confidence. As decoding progresses, $r_t$ decreases, weakening this penalty and allowing confidence to play a greater role in position selection.

Using these scores, we select $\mathcal R_t=\operatorname{TopK}_{i\in\mathcal M_t}(s_{t,i},k_t)$, preserving the original reveal budget $k_t$. Then, we fill each selected position with its current original-image prediction $a_{t,i}$, while unselected positions remain masked and retain their updated histories for reassessment at the next step. Together, these components enable \MVM{} to integrate visual evidence into prediction selection consistently and adaptively. By prioritizing supported predictions and allowing weaker ones to be reassessed as context evolves, the method helps mitigate hallucinations while preserving parallel decoding, without additional training or extra denoising steps.

\begin{figure}[t]
    \centering
    \includegraphics[width=\columnwidth]
    {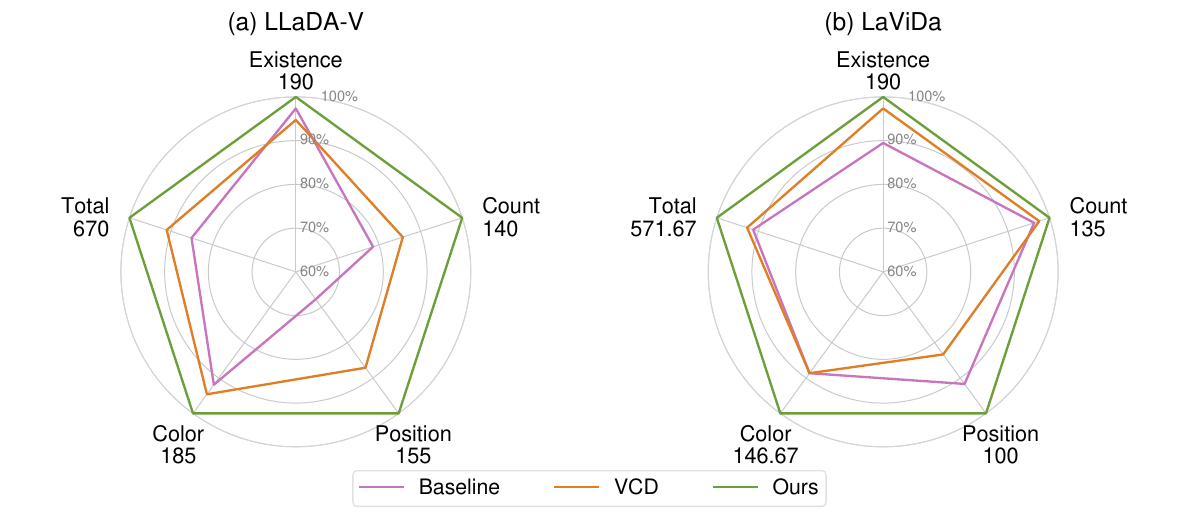}
    \caption{MME results on (a) LLaDA-V and (b) LaViDa.
    Total denotes the sum of the four subtask scores.
    Radial ticks span 60\%--100\% of each axis's maximum
    score among the compared methods, with the raw
    maximum displayed outside the axis.}
    \label{fig:mme_categories}
\end{figure}

\input{tables/ablation.tex}

%% file: tables/pope_main.tex

\begin{table*}[t]
\centering
\begingroup
\setlength{\tabcolsep}{3pt}
\renewcommand{\arraystretch}{0.97}

\newcommand{\popegain}[1]{%
    {\scriptsize\textcolor[RGB]{0,145,120}{$+#1\uparrow$}}}
\newcommand{\popeloss}[1]{%
    {\scriptsize\textcolor[RGB]{190,75,75}{$-#1\downarrow$}}}

\begin{tabular*}{\textwidth}
    {@{\extracolsep{\fill}}lllcccccccc@{}}
\toprule
\multirow{2}{*}{\textbf{Dataset}} &
\multirow{2}{*}{\textbf{Setting}} &
\multirow{2}{*}{\textbf{Method}} &
\multicolumn{4}{c}{\textbf{LLaDA-V}} &
\multicolumn{4}{c}{\textbf{LaViDa}} \\
\cmidrule(lr){4-7}
\cmidrule(lr){8-11}
& & &
Acc.$\uparrow$ & $\Delta A$ & F1$\uparrow$ & $\Delta F$ &
Acc.$\uparrow$ & $\Delta A$ & F1$\uparrow$ & $\Delta F$ \\
\midrule

\multirow{9}{*}{COCO}
& \multirow{3}{*}{\textit{Random}}
& Vanilla
& 84.73 & -- & 82.87 & --
& 72.80 & -- & 65.34 & -- \\
& & VCD
& 86.80 & \popegain{2.07} & 85.58 & \popegain{2.71}
& 74.27 & \popegain{1.47} & 67.94 & \popegain{2.60} \\
& & \textbf{VisualMargin}
& \textbf{88.13} & \popegain{3.40}
& \textbf{87.30} & \popegain{4.43}
& \textbf{77.10} & \popegain{4.30}
& \textbf{72.84} & \popegain{7.50} \\
\addlinespace[2pt]

& \multirow{3}{*}{\textit{Popular}}
& Vanilla
& 83.93 & -- & 82.04 & --
& 72.00 & -- & 64.47 & -- \\
& & VCD
& 84.80 & \popegain{0.87} & 83.20 & \popegain{1.16}
& 74.57 & \popegain{2.57} & 68.54 & \popegain{4.07} \\
& & \textbf{VisualMargin}
& \textbf{87.63} & \popegain{3.70}
& \textbf{86.78} & \popegain{4.74}
& \textbf{76.67} & \popegain{4.67}
& \textbf{72.66} & \popegain{8.19} \\
\addlinespace[2pt]

& \multirow{3}{*}{\textit{Adversarial}}
& Vanilla
& 83.40 & -- & 81.01 & --
& 71.37 & -- & 62.64 & -- \\
& & VCD
& 84.30 & \popegain{0.90} & 82.31 & \popegain{1.30}
& 71.87 & \popegain{0.50} & 63.71 & \popegain{1.07} \\
& & \textbf{VisualMargin}
& \textbf{85.10} & \popegain{1.70}
& \textbf{84.05} & \popegain{3.04}
& \textbf{73.73} & \popegain{2.36}
& \textbf{67.11} & \popegain{4.47} \\
\midrule

\multirow{9}{*}{GQA}
& \multirow{3}{*}{\textit{Random}}
& Vanilla
& 84.60 & -- & 83.35 & --
& 72.60 & -- & 66.48 & -- \\
& & VCD
& 85.50 & \popegain{0.90} & 84.40 & \popegain{1.05}
& 74.23 & \popegain{1.63} & 69.04 & \popegain{2.56} \\
& & \textbf{VisualMargin}
& \textbf{87.67} & \popegain{3.07}
& \textbf{87.36} & \popegain{4.01}
& \textbf{76.67} & \popegain{4.07}
& \textbf{73.32} & \popegain{6.84} \\
\addlinespace[2pt]

& \multirow{3}{*}{\textit{Popular}}
& Vanilla
& 80.70 & -- & 79.71 & --
& 68.83 & -- & 63.12 & -- \\
& & VCD
& 80.23 & \popeloss{0.47} & 79.14 & \popeloss{0.57}
& 68.70 & \popeloss{0.13} & 63.25 & \popegain{0.13} \\
& & \textbf{VisualMargin}
& \textbf{83.53} & \popegain{2.83}
& \textbf{83.15} & \popegain{3.44}
& \textbf{71.83} & \popegain{3.00}
& \textbf{69.06} & \popegain{5.94} \\
\addlinespace[2pt]

& \multirow{3}{*}{\textit{Adversarial}}
& Vanilla
& 79.57 & -- & 79.23 & --
& 67.57 & -- & 63.02 & -- \\
& & VCD
& 80.63 & \popegain{1.06} & 80.40 & \popegain{1.17}
& 68.63 & \popegain{1.06} & 64.80 & \popegain{1.78} \\
& & \textbf{VisualMargin}
& \textbf{83.27} & \popegain{3.70}
& \textbf{83.68} & \popegain{4.45}
& \textbf{72.27} & \popegain{4.70}
& \textbf{71.89} & \popegain{8.87} \\
\midrule

\multirow{9}{*}{A-OKVQA}
& \multirow{3}{*}{\textit{Random}}
& Vanilla
& 83.63 & -- & 81.82 & --
& 71.73 & -- & 64.40 & -- \\
& & VCD
& 82.97 & \popeloss{0.66} & 80.70 & \popeloss{1.12}
& 71.07 & \popeloss{0.66} & 63.71 & \popeloss{0.69} \\
& & \textbf{VisualMargin}
& \textbf{86.33} & \popegain{2.70}
& \textbf{85.37} & \popegain{3.55}
& \textbf{74.97} & \popegain{3.24}
& \textbf{70.35} & \popegain{5.95} \\
\addlinespace[2pt]

& \multirow{3}{*}{\textit{Popular}}
& Vanilla
& 80.17 & -- & 80.04 & --
& 68.27 & -- & 64.24 & -- \\
& & VCD
& 79.77 & \popeloss{0.40} & 79.66 & \popeloss{0.38}
& 69.70 & \popegain{1.43} & 66.52 & \popegain{2.28} \\
& & \textbf{VisualMargin}
& \textbf{83.17} & \popegain{3.00}
& \textbf{83.59} & \popegain{3.55}
& \textbf{71.97} & \popegain{3.70}
& \textbf{71.44} & \popegain{7.20} \\
\addlinespace[2pt]

& \multirow{3}{*}{\textit{Adversarial}}
& Vanilla
& 77.90 & -- & 77.56 & --
& 66.10 & -- & 61.35 & -- \\
& & VCD
& 78.83 & \popegain{0.93} & 78.68 & \popegain{1.12}
& 67.37 & \popegain{1.27} & 63.78 & \popegain{2.43} \\
& & \textbf{VisualMargin}
& \textbf{81.27} & \popegain{3.37}
& \textbf{81.68} & \popegain{4.12}
& \textbf{70.13} & \popegain{4.03}
& \textbf{69.93} & \popegain{8.58} \\
\bottomrule
\end{tabular*}
\endgroup

\caption{POPE results (\%) on two dMLLMs.
$\Delta A$ and $\Delta F$ denote accuracy and F1 changes
in percentage points from the corresponding Vanilla baseline.
Best accuracy and F1 scores are bold.}
\label{tab:pope_main}
\end{table*}

%% file: tables/ablation.tex

\begin{table}[t]
    \centering
    \caption{Ablation results on LLaDA-V across nine
    POPE subsets, measured by Acc. and F1 (\%).
    Best results are shown in bold.}
    \label{tab:ablation_lladav}
    \scriptsize
    \setlength{\tabcolsep}{2pt}
    \renewcommand{\arraystretch}{1.12}
    \begin{tabular*}{\columnwidth}
        {@{\extracolsep{\fill}}llcccccc@{}}
        \toprule
        \multirow{2}{*}{Dataset}
        & \multirow{2}{*}{Variant}
        & \multicolumn{2}{c}{Random}
        & \multicolumn{2}{c}{Popular}
        & \multicolumn{2}{c}{Adversarial} \\
        \cmidrule(lr){3-4}
        \cmidrule(lr){5-6}
        \cmidrule(lr){7-8}
        & & Acc. & F1 & Acc. & F1 & Acc. & F1 \\
        \midrule

        \multirow{5}{*}{COCO}
        & Vanilla
        & 84.73 & 82.87 & 83.93 & 82.04 & 83.40 & 81.01 \\
        & VM only
        & 86.63 & 85.59 & 86.07 & 84.96 & 83.27 & 81.90 \\
        & w/o Mom.
        & 86.90 & 85.88 & 86.80 & 85.78 & 83.67 & 82.37 \\
        & w/o Sched.
        & 87.87 & 86.97 & 87.20 & 86.24 & 84.73 & 83.61 \\
        & \textbf{Full}
        & \textbf{88.13} & \textbf{87.30}
        & \textbf{87.63} & \textbf{86.78}
        & \textbf{85.10} & \textbf{84.05} \\
        \midrule

        \multirow{5}{*}{GQA}
        & Vanilla
        & 84.60 & 83.35 & 80.70 & 79.71 & 79.57 & 79.23 \\
        & VM only
        & 85.47 & 85.02 & 81.90 & 81.49 & 81.63 & 81.96 \\
        & w/o Mom.
        & 85.73 & 85.28 & 82.07 & 81.59 & 81.80 & 82.13 \\
        & w/o Sched.
        & 86.83 & 86.44 & 82.57 & 82.11 & 82.67 & 83.07 \\
        & \textbf{Full}
        & \textbf{87.67} & \textbf{87.36}
        & \textbf{83.53} & \textbf{83.15}
        & \textbf{83.27} & \textbf{83.68} \\
        \midrule

        \multirow{5}{*}{A-OKVQA}
        & Vanilla
        & 83.63 & 81.82 & 80.17 & 80.04 & 77.90 & 77.56 \\
        & VM only
        & 84.20 & 82.96 & 81.33 & 81.69 & 79.37 & 79.72 \\
        & w/o Mom.
        & 84.47 & 83.32 & 81.77 & 82.12 & 80.20 & 80.60 \\
        & w/o Sched.
        & 85.33 & 84.20 & 82.53 & 82.88 & 80.93 & 81.37 \\
        & \textbf{Full}
        & \textbf{86.33} & \textbf{85.37}
        & \textbf{83.17} & \textbf{83.59}
        & \textbf{81.27} & \textbf{81.68} \\
        \bottomrule
    \end{tabular*}
\end{table}

%% file: 05-experiment/experiment.tex
\section{Experiments}
\label{sec:experiments}

\subsection{Experimental Setup}

\begin{figure*}[t]
    \centering
    \includegraphics[width=\textwidth]
    {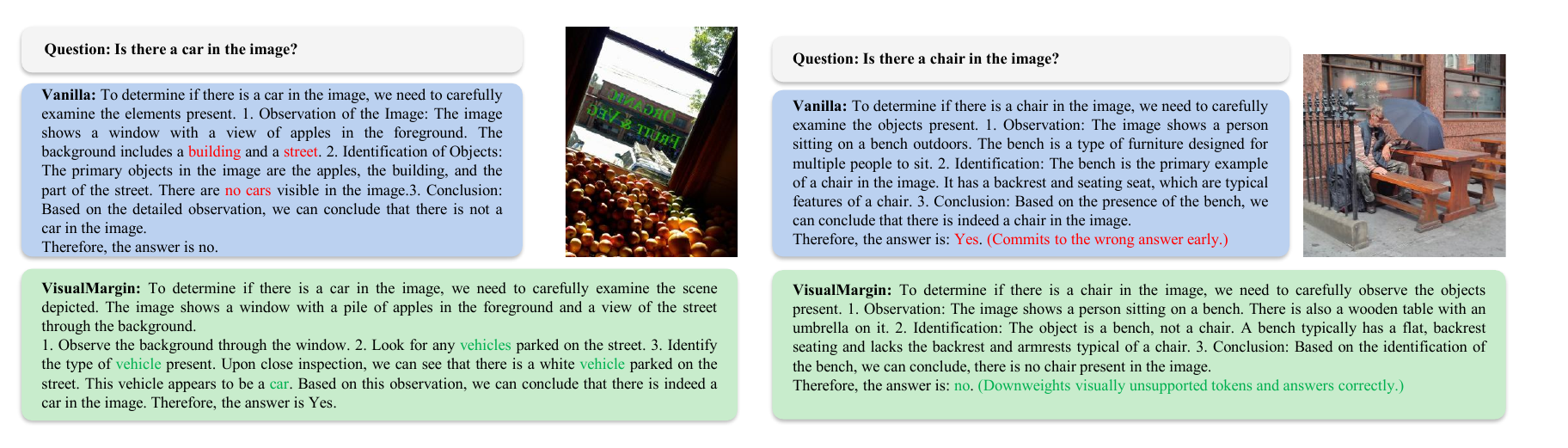}
    \caption{Qualitative comparison of Vanilla and
    VisualMargin on object existence questions.}
    \label{fig:case_study}
\end{figure*}

\paragraph{Benchmarks and metrics.}
We evaluate object hallucination on POPE~\cite{li2023evaluating} across COCO~\cite{lin2014microsoft},
GQA~\cite{hudson2019gqa}, and A-OKVQA~\cite{schwenk2022okvqa} under the Random, Popular, and
Adversarial settings, reporting accuracy and F1.
We also evaluate four hallucination-related MME~\cite{fu2026mme} subtasks(Existence, Count, Position, and Color), reporting their
official scores and the total.

\paragraph{Models and baselines.}
We evaluate \emph{\VM} on two dMLLMs, LLaDA-V~\cite{you2026llada} and
LaViDa~\cite{li2026lavida}, comparing it with Vanilla decoding and VCD~\cite{leng2024mitigating} reproduced on each backbone.
All methods use pretrained parameters without additional
training and share the same evaluation prompts and
scoring procedure within each backbone.
Detailed baseline descriptions and implementation
settings are provided in Appendix~\ref{app:experimental_setup}.

\subsection{Results on POPE}
\label{sec:pope_results}

Table~\ref{tab:pope_main} compares \emph{\VM} with Vanilla and VCD on LLaDA-V and LaViDa. \ding{182} \textbf{Comparison with Vanilla.} \emph{\VM} consistently improves accuracy and F1
on both backbones, supporting our strategy of combining
visual support with prediction confidence to guide
position selection. \ding{183} \textbf{Comparison with VCD.}
Moreover, \emph{\VM} outperforms VCD across all subsets. While VCD occasionally degrades baseline performance, \emph{\VM} maintains consistent gains, supporting the use of visual contrast to guide token commitment during diffusion decoding.
\ding{184} \textbf{Consistency across settings.} These gains extend across COCO, GQA, and A-OKVQA and persist under the Adversarial setting.

\subsection{Results on MME}
\label{sec:mme_results}

Figure~\ref{fig:mme_categories} compares the three
methods on MME.
\ding{182} \textbf{Overall performance.}
\emph{\VM} outperforms Vanilla and VCD on all four subtasks and the total score for both backbones, showing consistent improvements across visual judgments.
\ding{183} \textbf{Subtask differences.}
More specifically, LLaDA-V benefits most in Position, while LaViDa shows larger gains in Existence and Color, indicating different improvement patterns across backbones.
\ding{184} \textbf{Broader visual understanding.}
These improvements extend the POPE findings beyond object existence to counting, spatial position, and color recognition, supporting the broader applicability of visual support in guiding position selection.

\subsection{Ablation Study}
\label{sec:ablation}

Table~\ref{tab:ablation_lladav} reports accuracy and F1 on LLaDA-V across nine POPE subsets. Vanilla denotes the original decoding; VM only excludes both momentum and strength scheduling, while w/o Mom.\ and w/o Sched.\ exclude only the named component from Full.
\ding{182} \textbf{Visual margin.} VM only improves F1 across all subsets and accuracy in most settings over Vanilla.
\ding{183} \textbf{Candidate-consistent momentum.} Adding momentum further improves both metrics, whether applied to VM only or w/o Mom.
\ding{184} \textbf{Progress-aware weighting.} Likewise, adding scheduling improves both VM only and w/o Sched.
Together, these results support combining visual support with momentum and progress-aware weighting, with Full achieving the best accuracy and F1 across all subsets.

\begin{figure}[t]
    \centering
    \includegraphics[width=\columnwidth]
    {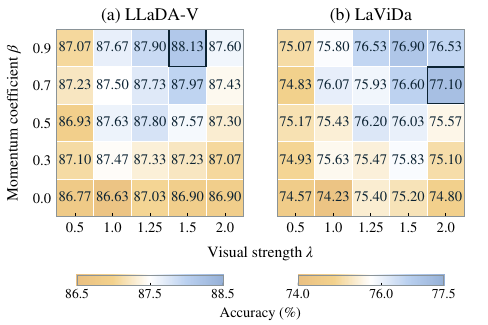}
    \caption{Joint sensitivity to the momentum coefficient $\beta$ and visual strength $\lambda$ on LLaDA-V and LaViDa.
    Values show accuracy (\%), with the best result for each backbone outlined in black.}
    \label{fig:parameter_sensitivity}
\end{figure}

\subsection{Case Study}
\label{sec:case_study}

Figure~\ref{fig:case_study} compares Vanilla and \emph{\VM} under identical images and prompts.
\ding{182} \textbf{Correcting category confusion.} Vanilla mistakes a bench for a chair. In contrast, \emph{\VM} explicitly distinguishes the bench from a chair and therefore correctly answers \texttt{No}.
\ding{183} \textbf{Recovering overlooked objects.} Vanilla misses the background car, whereas \emph{\VM} identifies the white car through the window and correctly answers \texttt{Yes}.
Together, these cases illustrate how \emph{\VM} improves object judgments by reducing both false positives and false negatives.

\subsection{Sensitivity Analysis}
\label{sec:sensitivity}

Figure~\ref{fig:parameter_sensitivity} examines the sensitivity of \emph{\VM} to visual strength $\lambda$ and momentum coefficient $\beta$ on LLaDA-V and LaViDa in POPE–COCO Random.
Both backbones maintain relatively stable accuracy across the tested parameter settings, with no sharp performance drops.
This suggests that \emph{\VM} is robust to parameter variation and performs consistently over a range of configurations.

%% file: 06-conclusion/conclusion.tex
\section{Conclusion}
In this work, we investigated hallucination mitigation in dMLLMs through visually guided position selection. Specifically, we proposed Momentum Visual Margin to combine relative visual support with candidate-consistent momentum and progress-aware weighting. Together, these components prioritize visually supported predictions while allowing weakly supported choices to be reconsidered before commitment. Experiments across multiple backbones and benchmarks demonstrate consistent improvements, while ablation and sensitivity analyses further support the method's effectiveness and robustness.

%% file: appendix/appendix.tex
\section{Extended Related Work}
\label{app:extended_relatedwork}

\subsection{Multimodal Hallucination}

Multimodal hallucinations occur when generated responses
contain claims that are inconsistent with the input image,
including incorrect objects, attributes, counts, and spatial
relationships.
Such errors can arise from imperfect visual perception,
biases in training data, or language priors that favor
plausible descriptions over image-specific evidence~\cite{li2023evaluating}.
Existing evaluation protocols examine these failures through
object-existence questions, image descriptions, and targeted
visual judgments.
These perspectives highlight that fluent generation and
strong general performance do not necessarily ensure
visual grounding.

\subsection{Hallucination Mitigation in MLLMs}

\paragraph{Training-time methods.}
Training-time approaches improve visual grounding by
modifying the data or objectives used to optimize a
model~\cite{sun2024aligning}.
Data-oriented strategies identify and correct unsupported
claims in visual instruction data, construct more reliable
image--text supervision, or introduce challenging negative
examples~\cite{liu2024mitigating}.
Other approaches employ contrastive objectives or preference
optimization, with fine-grained human feedback providing
supervision for visually grounded alignment~\cite{yu2024rlhf}.
These methods can improve the model's underlying behavior,
but require parameter updates and additional training
resources.
Their effectiveness also depends on the coverage and quality
of the supervision.

\paragraph{Inference-time methods.}
Inference-time approaches intervene in the inputs, internal
computations, or outputs of an existing model.
They can be broadly organized into four groups.
Contrastive and modified decoding methods recalibrate token
scores by comparing predictions under different visual
conditions~\cite{leng2024mitigating} or penalizing patterns
associated with hallucination.
Detection and revision pipelines identify unsupported claims
and correct them through additional visual
verification~\cite{yin2024woodpecker}.
Attention and prompt interventions increase the influence
of relevant image content by adjusting attention
distributions~\cite{liu2024paying} or input instructions.
Activation-level methods steer hidden representations toward
visual evidence~\cite{pmlr-v267-li25ca} or away from
directions associated with hallucination.
These groups are not mutually exclusive and can be combined
within a single framework.

\section{Algorithm and Decoding Workflow}
\label{app:algorithm}

Algorithm~\ref{alg:mvm} summarizes Momentum Visual Margin.
Both visual branches share the same textual context and
evaluate the ordered candidate pair selected from the
original-image logits.
The momentum history resets whenever this ordered pair changes.

\begin{figure*}[t]
\centering
\begin{minipage}{0.96\textwidth}
\refstepcounter{mvmalgorithm}\label{alg:mvm}
\hrule\vspace{4pt}
\textbf{Algorithm \themvmalgorithm: Momentum Visual Margin Decoding}
\vspace{4pt}\hrule\vspace{5pt}
\textbf{Input:} Frozen backbone $f_\theta$, visual encoder $E$, image $I$, query $X$, initial response $Y^{(1)}$, reveal budgets $\{k_t\}_{t=1}^{T}$, $\beta\in[0,1)$, $\lambda\geq0$.\\
\textbf{Output:} Completed response $Y^{(T+1)}$.
\begin{enumerate}
\setlength{\itemsep}{1pt}\setlength{\parskip}{0pt}
\item Construct the constant-gray reference $\widetilde I=\mathcal D(I)$; obtain $V=E(I)$ and $\widetilde V=E(\widetilde I)$.
\item Set $N_m$ to the initial masked-position count; initialize each position's previous pair as undefined.
\item \textbf{for} $t=1,\ldots,T$ \textbf{do}
\item \hspace*{1em} Identify remaining masked positions $\mathcal M_t$; stop if none remain.
\item \hspace*{1em} Evaluate $\mathbf z_t=f_\theta(V,X,Y^{(t)})$ and $\widetilde{\mathbf z}_t=f_\theta(\widetilde V,X,Y^{(t)})$.
\item \hspace*{1em} \textbf{for each} $i\in\mathcal M_t$ \textbf{do}
\item \hspace*{2em} Obtain original-image top-1 $a_{t,i}$, top-2 $b_{t,i}$, confidence $p_t(a_{t,i}\mid i)$, and pair $c_{t,i}=(a_{t,i},b_{t,i})$.
\item \hspace*{2em} $\Delta_{t,i}\leftarrow([\mathbf z_{t,i}]_{a_{t,i}}-[\mathbf z_{t,i}]_{b_{t,i}})-([\widetilde{\mathbf z}_{t,i}]_{a_{t,i}}-[\widetilde{\mathbf z}_{t,i}]_{b_{t,i}})$.
\item \hspace*{2em} \textbf{if} a previous pair exists and $c_{t,i}=c_{t-1,i}$ \textbf{then}
\item \hspace*{3em} $\bar\Delta_{t,i}\leftarrow\beta\bar\Delta_{t-1,i}+(1-\beta)\Delta_{t,i}$.
\item \hspace*{2em} \textbf{else} $\bar\Delta_{t,i}\leftarrow\Delta_{t,i}$.
\item \hspace*{2em} Save $c_{t,i}$ and $\bar\Delta_{t,i}$ as this position's history.
\item \hspace*{1em} \textbf{end for}
\item \hspace*{1em} $r_t\leftarrow|\mathcal M_t|/N_m$; compute $s_{t,i}=p_t(a_{t,i}\mid i)\,\sigma(\bar\Delta_{t,i})^{\lambda r_t}$ for all $i\in\mathcal M_t$.
\item \hspace*{1em} $\mathcal R_t\leftarrow\operatorname{TopK}_{i\in\mathcal M_t}(s_{t,i},k_t)$; copy $Y^{(t)}$ to $Y^{(t+1)}$.
\item \hspace*{1em} Commit $Y_i^{(t+1)}\leftarrow a_{t,i}$ for $i\in\mathcal R_t$; retain other positions unchanged.
\item \hspace*{1em} Discard histories for committed positions and retain histories for positions that remain masked.
\item \textbf{end for}
\item \textbf{return} the completed response.
\end{enumerate}
\vspace{3pt}\hrule
\end{minipage}
\end{figure*}

\section{Computational Complexity}
\label{app:complexity}

Let $T$ denote the number of denoising steps, $m_t$ the
number of masked positions at step $t$, $N_m$ the initial
masked-response length, and $Q$ the vocabulary size.
Let $C_{\mathrm{enc}}$ be the cost of encoding one image
and $F_t$ the cost of one language-backbone evaluation,
including the vocabulary projection.
With image embeddings computed once and reused, the total
cost is
\begin{equation}
\begin{aligned}
C_{\mathrm{MVM}}={}&
2C_{\mathrm{enc}}+2\sum_{t=1}^{T}F_t\\
&+O\!\left(
\sum_{t=1}^{T}(m_tQ+m_t\log m_t)
\right).
\end{aligned}
\label{eq:app_total_cost}
\end{equation}
The postprocessing terms account for candidate extraction
and confidence normalization, and for position ranking by
full sorting.
Once the candidate logits are available, visual-margin
computation, momentum updates, and progress-aware weighting
require only $O(m_t)$ operations per step.
The main additional computation over Vanilla is one
reference-image backbone evaluation per step; this does not
imply an exact twofold increase in measured latency.

Persistent momentum history requires $O(N_m)$ additional
storage: two token IDs and one scalar per position.
Full masked-position logits require $O(m_tQ)$ temporary
storage per branch.
The method neither stores the complete denoising trajectory
nor introduces learned parameters.

\section{Experimental Details}
\label{app:experimental_setup}

\subsection{Datasets and Metrics}

\paragraph{POPE.}
POPE evaluates object hallucination through binary questions
about whether a specified object appears in an image.
Positive questions refer to present objects, whereas negative
questions refer to absent objects.
We evaluate images from COCO, GQA, and A-OKVQA under three
negative-sampling settings.
Random samples absent objects randomly; Popular selects
frequently occurring objects that are absent from the image;
Adversarial selects absent objects that frequently co-occur
with those present.
The latter two settings test whether object frequency and
co-occurrence priors lead to unsupported positive answers.

The three image sources and three sampling settings yield
nine evaluation subsets.
Each subset contains 3,000 questions, balanced between
1,500 positive and 1,500 negative examples.
We report accuracy and F1 as percentages for each subset,
treating object presence as the positive class.
Accuracy measures the proportion of correct answers,
while F1 combines precision $P$ and recall $R$ as
$2PR/(P+R)$.
Together, these metrics capture overall correctness and
performance on positive object-existence predictions.

\paragraph{MME.}
MME evaluates multimodal understanding through targeted
perception and cognition tasks.
We use four perception subtasks closely related to
hallucination: Existence, Count, Position, and Color.
They assess whether a model correctly identifies object
presence, object quantities, spatial relationships, and
object colors, respectively.
These tasks complement POPE by extending evaluation beyond
object existence.

MME associates each image with a pair of yes/no questions.
Following its scoring protocol, each category score is the
sum of question-level accuracy and paired-question accuracy,
both expressed as percentages.
The latter counts an image as correct only when both
associated questions are answered correctly.
Each category therefore has a maximum score of 200.
We report the four category scores and their sum, with a
maximum of 800 for this evaluated subset of MME.

\subsection{Backbones and Baselines}

\paragraph{LLaDA-V.}
LLaDA-V extends the LLaDA diffusion language model to
multimodal understanding by connecting visual
representations to the language backbone and training it
on visual instructions.
Conditioned on an image and a textual query, it predicts
masked response tokens using bidirectional context and
iteratively reveals selected positions.
This architecture allows visual support to influence which
predictions are committed at each denoising step.

\paragraph{LaViDa.}
LaViDa is a family of vision--language diffusion models that
combines a visual encoder with a diffusion language backbone
through multimodal training.
It also supports parallel masked-token prediction and
flexible generation order.
Evaluating both LLaDA-V and LaViDa allows us to examine
whether the proposed position-selection strategy transfers
across different pretrained multimodal diffusion backbones.
All evaluated model parameters remain frozen.

\paragraph{VCD.}
Visual Contrastive Decoding contrasts predictions under
original and perturbed images to mitigate hallucinations.
We reproduce VCD on both backbones by adjusting token
scores at masked positions.
The reproduction retains the backbone's original
position-selection rule and per-step reveal budget,
without additional visual reweighting of position
priorities.

\subsection{Implementation Details}

We conduct experiments on POPE and the four selected MME
subtasks using pretrained LLaDA-V and LaViDa, with all model
parameters kept frozen.
Within each backbone, all methods share the same evaluation
prompts and scoring procedure.
Both backbones use a generation length of 128 tokens and
32 denoising steps, with the temperature set to zero.
The response is decoded as a single block without further
partitioning.
All experiments use FP16 precision and are conducted using
three NVIDIA A100 GPUs.
Table~\ref{tab:implementation} summarizes the generation
settings and the backbone-specific momentum coefficients
and visual strengths.

\begin{table}[t]
\centering
\small
\setlength{\tabcolsep}{5pt}
\begin{tabular}{lcc}
\toprule
Parameter & LLaDA-V & LaViDa \\
\midrule
Generation length & 128 & 128 \\
Denoising steps & 32 & 32 \\
Number of blocks & 1 & 1 \\
Temperature & 0 & 0 \\
Momentum coefficient $\beta$ & 0.9 & 0.7 \\
Visual strength $\lambda$ & 1.5 & 2.0 \\
Inference precision & FP16 & FP16 \\
\midrule
GPU resources & \multicolumn{2}{c}{3 $\times$ NVIDIA A100} \\
\bottomrule
\end{tabular}
\caption{Implementation settings for LLaDA-V and LaViDa.}
\label{tab:implementation}
\end{table}

\paragraph{Evaluation prompts.}
We report the evaluation prompts below, where
\texttt{\{question\}} denotes the original benchmark question.
For POPE and MME, we use the following prompt:

\begin{quote}
\small\ttfamily\raggedright
Answer the following question about the image.
The final answer must be exactly yes or no.
Question: \{question\}
\end{quote}

\section{Additional Case Studies}
\label{app:additional_cases}

\begin{figure*}[t]
    \centering
    \includegraphics[width=\textwidth]
    {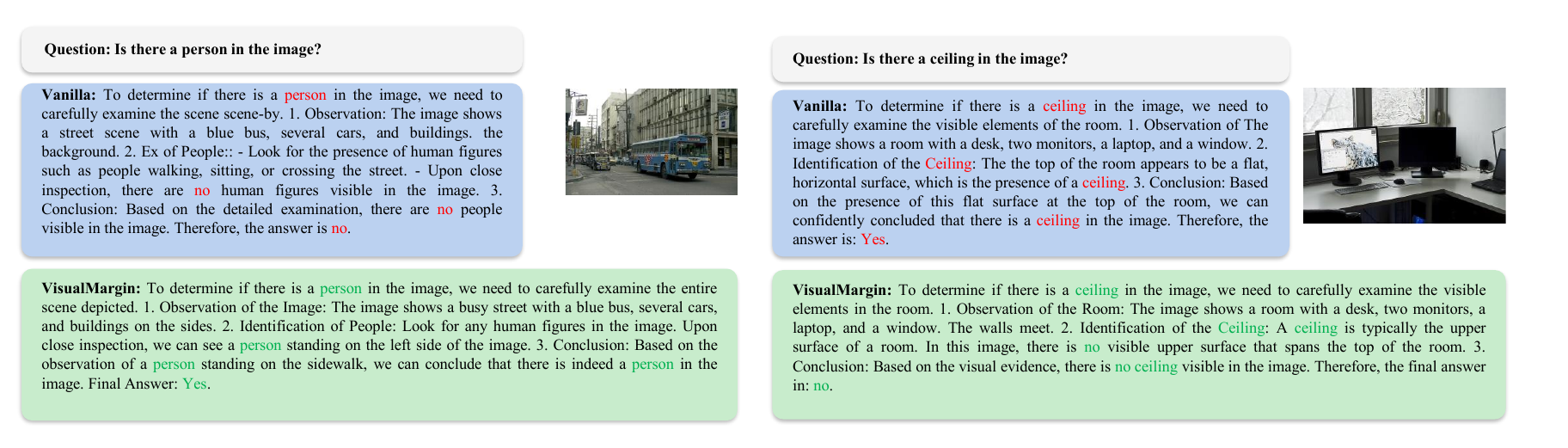}
    \caption{Additional qualitative example (Case 1).}
    \label{fig:appendix_case1}
\end{figure*}

\begin{figure*}[t]
    \centering
    \includegraphics[width=\textwidth]
    {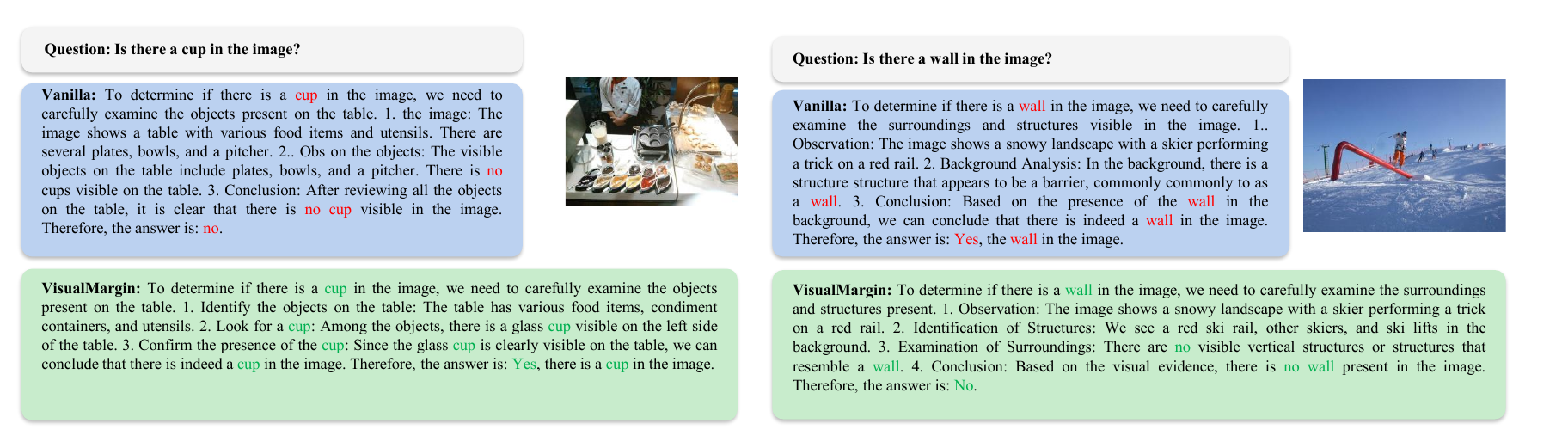}
    \caption{Additional qualitative example (Case 2).}
    \label{fig:appendix_case2}
\end{figure*}

\begin{figure*}[t]
    \centering
    \includegraphics[width=\textwidth]
    {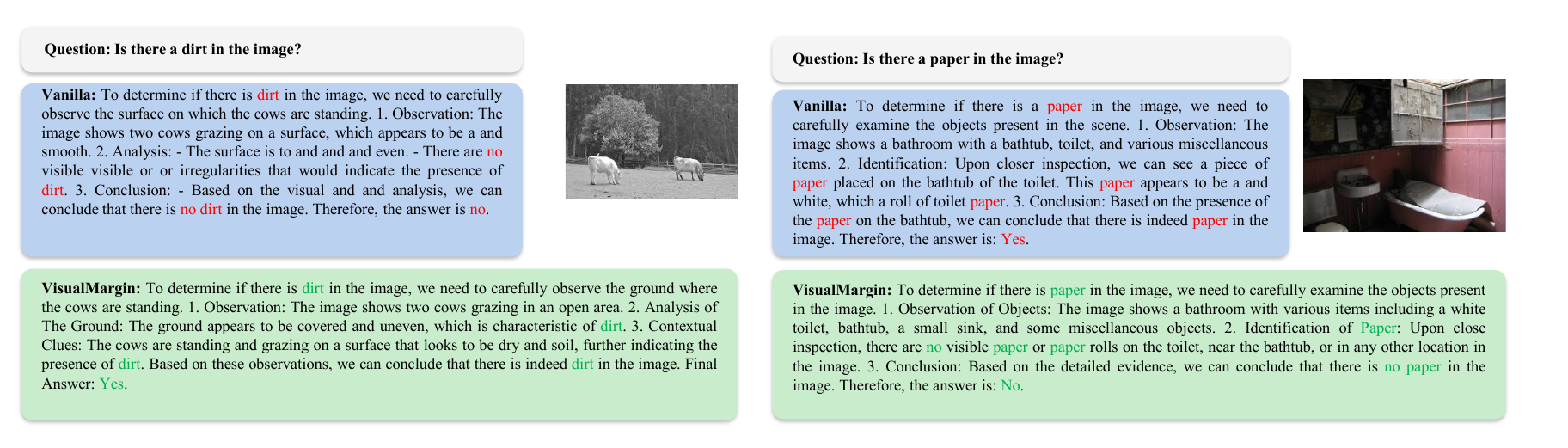}
    \caption{Additional qualitative example (Case 3).}
    \label{fig:appendix_case3}
\end{figure*}

\begin{figure*}[t]
    \centering
    \includegraphics[width=\textwidth]
    {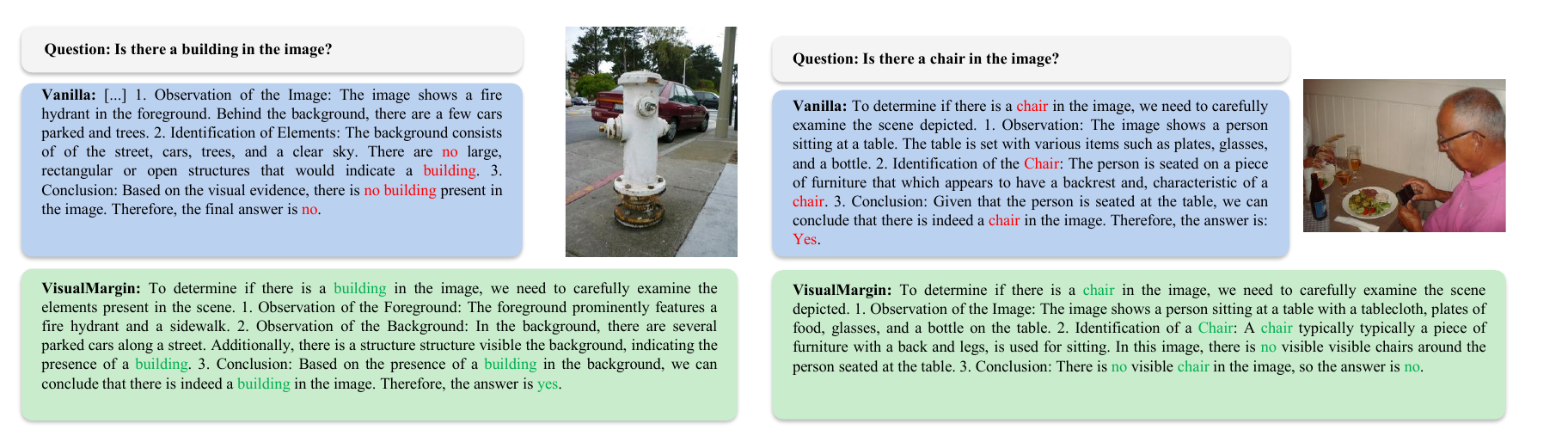}
    \caption{Additional qualitative example (Case 4).}
    \label{fig:appendix_case4}
\end{figure*}

Figures~\ref{fig:appendix_case1}--\ref{fig:appendix_case4}
present eight additional qualitative examples.

